\documentclass[10pt,twocolumn,letterpaper]{article}

\usepackage[pagenumbers]{cvpr} 

\usepackage{cuted} 

\usepackage{currfile} 

\usepackage{caption} 
\definecolor{cvprblue}{rgb}{0.21,0.49,0.74}
\usepackage[pagebackref,breaklinks,colorlinks,allcolors=cvprblue]{hyperref}

\usepackage{xcolor}
\usepackage[normalem]{ulem}
\definecolor{revisioncolor}{RGB}{145,35,130}

\def\confName{CVPR}
\def\confYear{2027}

\title{Modeling Spatial Transformations \\ Instead of Memorizing Transformed Appearances}

\author{Alexander Gielisse, Vladimir Rullens, Soumen Sinha, Jan van Gemert\\
Delft University of Technology
}

\begin{document}
\maketitle

\begin{abstract}
How difficult is it to learn appearance variation versus spatial variation? We systematically compare learning appearance versus spatial-transformations and measure their costs in data efficiency, parameter efficiency, and their generalization ability. We evaluate Vision Transformers, ConvNeXts, Spatial Transformer Networks, and $C_4$ rotation-invariant CNNs. Even with spatial inductive biases and training-time augmentation, classifiers remain substantially less data-efficient than when the applied transformations are known and inverted. Increasing classifier capacity improves recognition but does not eliminate this gap, while reducing capacity does not automatically encourage transformation invariance. We further find a striking failure of compositional generalization: classifiers trained on affine-transformed even digits and aligned odd digits almost completely fail to recognize transformed odd digits, despite having encountered both the classes and the transformation distribution during training. To investigate whether explicitly representing transformations can mitigate these costs, we introduce Transform-Parameterized Implicit Neural Representations (TP-INR), which learn an appearance initialization and jointly fit appearance and six affine parameters to each observation through reconstruction. TP-INR preprocessing substantially improves data efficiency across architectures, benefits classifiers with limited capacity, and partially mitigates the failure to generalize to unseen class-transformation combinations. Together, these results expose the limitations of learning spatial robustness solely from transformed examples and demonstrate the potential of modeling transformation structure.
\end{abstract}
\section{Introduction}

\begin{figure}[t]
    \centering
    \includegraphics[width=0.8\linewidth]{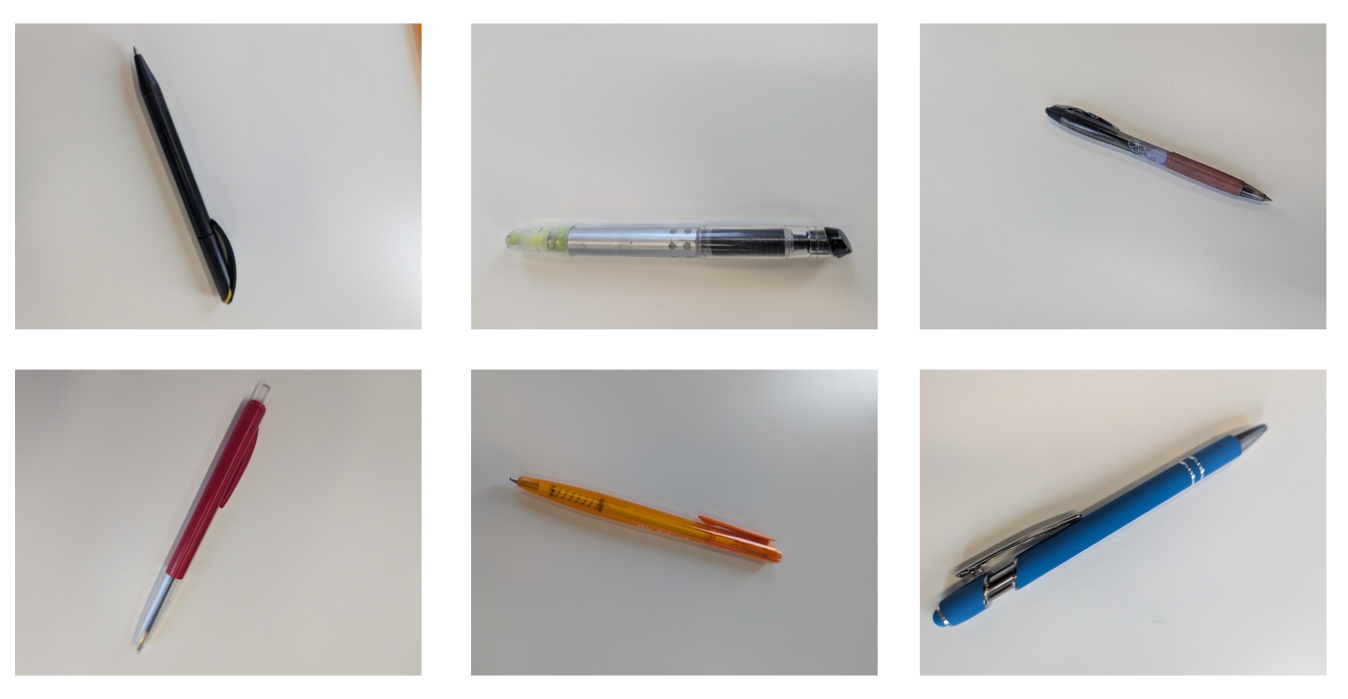}
    \caption{
        \textbf{Appearance and spatial variation.}
        Pens vary in appearance and viewing geometry while retaining their class identity. Recognition must accommodate both sources of variation, although only appearance distinguishes the class. We question whether learning spatial transformations can generalize, and be reused across appearances.
    }
    \label{fig:appearance_geometry}

    \vspace{0.8em}

    \includegraphics[width=\linewidth]{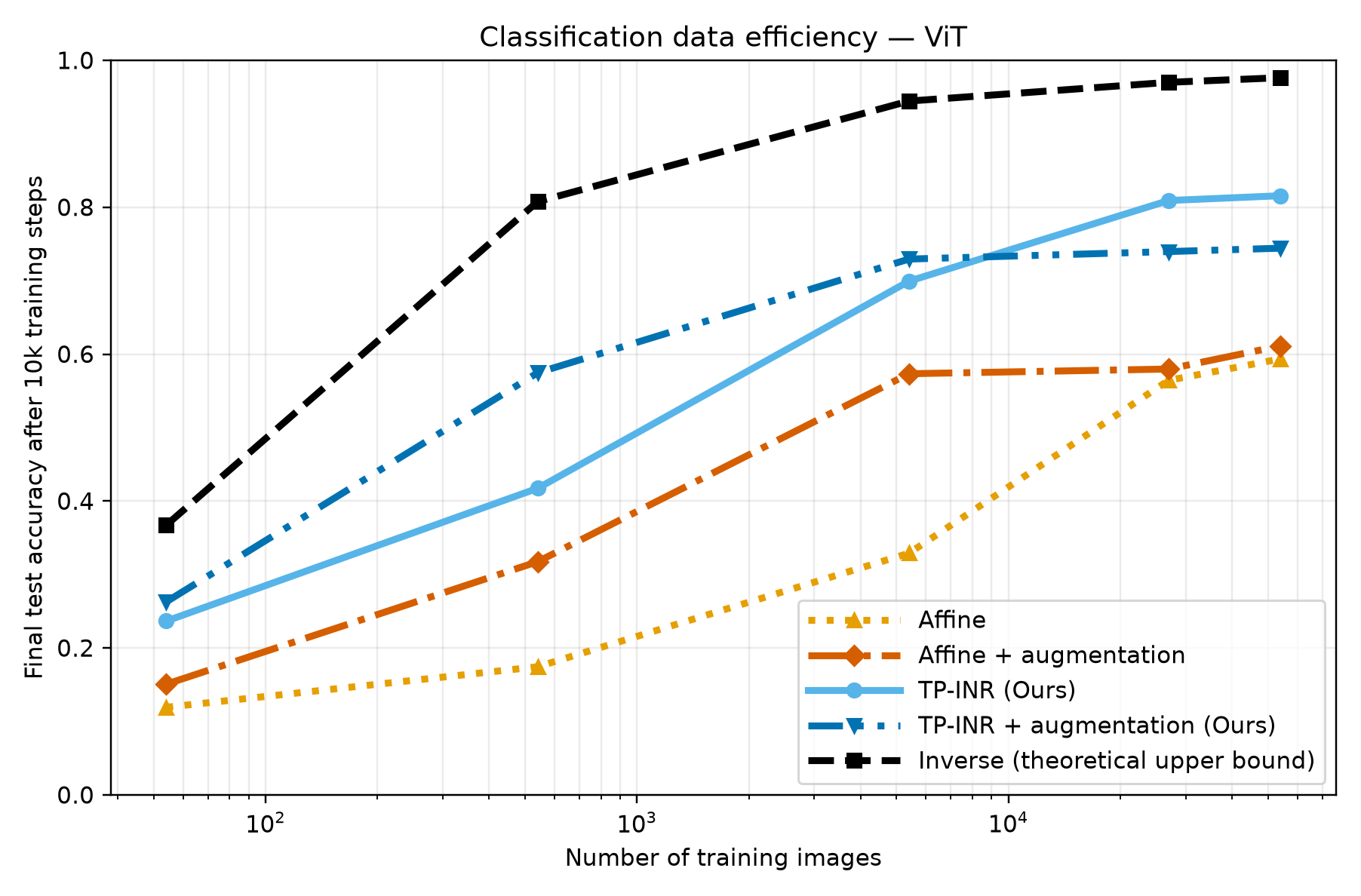}
    \caption{
        \textbf{The data cost of learning spatial transformations.} Accuracy of a ViT as a function of training samples. For appearance-only, using the ground truth inverse of the affine transformations, a ViT trained on just $540$ examples achieves approximately $80\%$ accuracy, exceeding the roughly $60\%$ achieved by a ViT trained on $54k$ affine-transformed examples with data augmentation. Despite using $100\times$ more labeled examples, the augmented classifier still performs substantially worse. This illustrates the substantial data cost of learning transformations.
    }
    \label{fig:exp1_vit}
\end{figure}

Modern image recognition systems achieve impressive robustness to spatial variation at substantial cost in data, parameters, and computation. Recognizing an object requires accounting for two sources of variation: its appearance, describing what the object looks like independently of its spatial configuration, and its spatial transformation, describing changes in position, rotation, scale, \etc, as illustrated in Figure~\ref{fig:appearance_geometry}. Large image recognition models can learn to recognize objects across these transformations by training on massive data-augmentated amounts of images; pushed to the extreme by large-scale pretrained foundation model~\citep{foundation_models}. This raises a basic question: can a model reuse its knowledge of a spatial transformation across different appearances, or must it memorize each appearance–transformation combination separately from examples?

In Figure~\ref{fig:exp1_vit} we illustrate the cost of learning affine transformations in terms of training data, where we compare to the inverse condition, which uses the known transformation to align each image, and to our method, TP-INR. More details of the setup and the method are explained below. A ViT trained on just 540 examples with known transformations inverted achieves approximately 80\% accuracy, outperforming a ViT trained on 54,000 affine-transformed examples with standard data augmentation, which achieves approximately 60\% accuracy. Despite using 100$\times$ more training examples, the augmented classifier still falls substantially short of the inverse-aligned reference. This is particularly striking because each affine transformation can be described by only six parameters. We also explore model capacity costs, in the experiments below.

\begin{figure}[t]
    \centering
    \begin{minipage}[t]{0.48\linewidth}
        \centering
        \includegraphics[width=\linewidth]{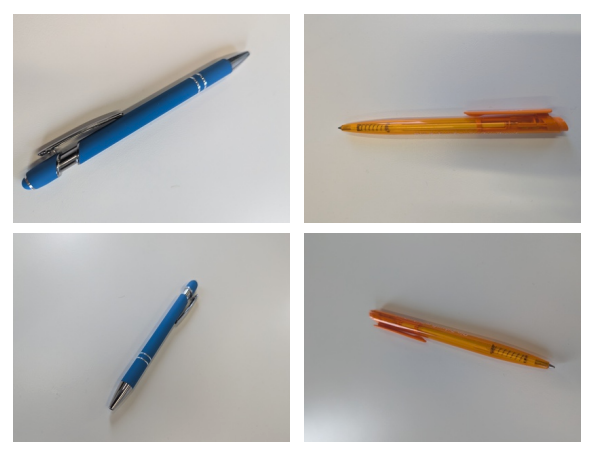}
        \par\smallskip
        \raggedright\small
        (a) Geometric transformations vary within the same object class (a \emph{pen}).
    \end{minipage}\hfill
    \begin{minipage}[t]{0.48\linewidth}
        \centering
        \includegraphics[width=\linewidth]{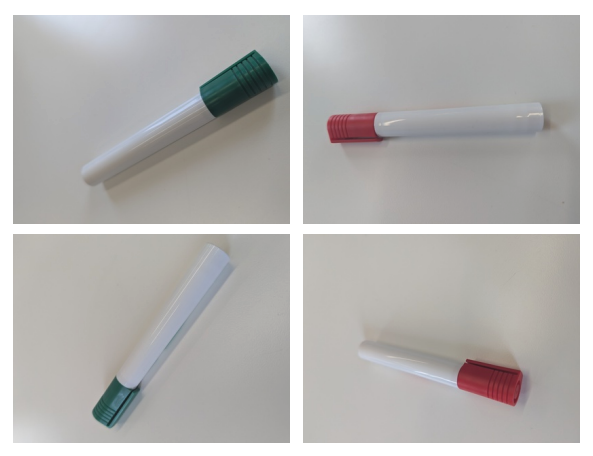}
        \par\smallskip
        \raggedright\small
        (b) Similar transformations occur in a different object class (a \emph{marker}).
    \end{minipage}
    \caption{
        \textbf{Should learning a transformation require seeing it in every object class?}
        Pens and markers differ in appearance, but both can undergo the same changes in position and orientation.
        A recognizer that has seen pens in many orientations and markers in only one should ideally recognize a marker in a new orientation: the object class and the spatial variation are already familiar, but their combination is new.
        Success requires transferring transformation robustness across classes, rather than learning it separately from transformed examples of each class.
        This distinction matters because learning transformation robustness separately for each class requires substantially more training data and classifier capacity than reusing transformation knowledge across classes.
    }
    \label{fig:pens_markers}
\end{figure}

A second question is whether learned transformation robustness generalizes across objects. If a classifier has learned to recognize an object under a particular transformation, can it apply that knowledge to another object without observing the same transformation again? Figure~\ref{fig:pens_markers} illustrates this challenge: a classifier that has learned to recognize rotated pens should ideally recognize rotated markers, even when rotated markers were absent from training.

Using controlled affine transformations, we study these questions across Vision Transformers \citep{vit}, ConvNeXts \citep{convnext}, Spatial Transformer Networks \citep{spatial_transformer}, and rotation-invariant convolutional networks \citep{chen2020group,group_equivariant_cnns,steerable_cnns}. These architectures allow us to investigate whether the cost of learning spatial transformations persists across different spatial inductive biases. We additionally compare against training-time affine data augmentation to examine whether generating additional transformed examples addresses these costs.

To investigate whether explicitly representing spatial transformations can reduce this cost, we propose Transform-Parameterized Implicit Neural Representations (TP-INR). Inspired by appearance models \citep{active_appearance_models} and analysis-by-synthesis \citep{neural_analysis_by_synthesis}, TP-INR separates appearance, represented by an implicit neural representation (INR) \citep{siren,data_to_functa,spatial_functa}, from spatial transformations, represented by six affine parameters. Rather than requiring a model to memorize transformation robustness entirely from examples, TP-INR jointly fits the appearance representation and affine parameters to each image by minimizing reconstruction error. The inferred transformation is then used to align the image before classification, without requiring class labels or transformation annotations during fitting.

Our experiments reveal a substantial cost associated with learning spatial transformations directly from examples. Even architectures with spatial inductive biases require considerable training data, and increasing model capacity does not eliminate this cost. Moreover, classifiers struggle to recognize familiar classes under familiar transformations when those specific combinations were absent during training. TP-INR substantially reduces these costs and partially mitigates this generalization failure. These findings suggest that explicitly representing spatial transformations offers a promising direction for developing more data- and parameter-efficient recognition systems.

Our main contributions are:
\begin{itemize}
    \item We systematically investigate the data and model capacity required to learn robustness to spatial transformations, using controlled affine transformations to isolate their cost across different recognition architectures.
    \item We investigate whether learned transformation robustness generalizes across object appearances. We find that existing architectures largely fail to recognize known classes under known transformations when these specific combinations were absent during training.
    \item We introduce Transform-Parameterized Implicit Neural Representations (TP-INR), which learn a shared appearance initialization and jointly fit appearance and affine transformation parameters for each image.
    \item We demonstrate that TP-INR preprocessing substantially improves data efficiency across recognition architectures, including those with spatial inductive biases, and reduces downstream classifier capacity requirements in our ViT experiments.
\end{itemize}

\section{Related work}

\paragraph{Appearance and geometry.} Separating appearance from geometry is a longstanding and extensively studied problem in computer vision. Classical approaches explored this separation through bilinear models of style and content~\citep{tenenbaum2000style_content}, convolutional sparse coding~\citep{convolutional_sparse_coding}, Active Appearance Models~\citep{active_appearance_models}, and 3D morphable models~\citep{blanz1999morphable}. Deep learning approaches have further explored disentangling appearance from geometric factors through inverse graphics~\citep{kulkarni2015inverse_graphics}, pose-invariant recognition~\citep{tran2017drgan}, and geometry-aware generative models~\citep{tran2019geometry_aware,wu2020unsupervised_3d,sahasrabudhe2019lifting}. Other methods explicitly represent spatial deformations separately from appearance using deforming autoencoders~\citep{shu2018deforming_autoencoders}, learned object landmarks~\citep{jakab2018landmarks}, deformable generators~\citep{xing2019deformable_generator}, and deformable templates~\citep{wadhwani2021geometry_appearance}. More recently, neural representations have extended this separation to 3D scenes and dynamic environments~\citep{niemeyer2021giraffe,park2021nerfies,tewari2022disentangled3d}. Together, these works establish appearance--geometry separation as a fundamental problem across recognition, generative modeling, and scene understanding, spanning classical statistical models to modern neural representations.

\paragraph{Learning and encoding spatial transformations.}
Spatial Transformer Networks~\citep{spatial_transformer,ic_stn} introduce differentiable spatial manipulation into recognition networks by learning input-dependent transformation parameters, while Deformable Convolutional Networks~\citep{deform_conv,deform_conv_v2} similarly learn input-dependent sampling locations. In contrast, group-equivariant networks encode predefined transformation structure directly into the architecture~\citep{group_equivariant_cnns,steerable_cnns}, and related work extends geometric structure to continuous neural fields~\citep{equivariant_neural_fields}. However, explicitly representing spatial transformations does not necessarily eliminate the need to learn transformation robustness from examples. Learned transformation predictors must infer how to transform each input, while architectures with predefined geometric structure may still need to learn robustness to transformations beyond those explicitly encoded.
The cost of learning transformation robustness has also been studied theoretically. Prior work shows that incorporating known invariances can substantially reduce the sample complexity and model requirements of learning~\citep{mei2021invariances,bietti2021sample_complexity,shao2022transformation_invariance}. Empirical studies further examine the benefits and limitations of learning invariance through data augmentation~\citep{lyle2020invariance,geiping2023augmentations}. However, the data and classifier-capacity costs of learning spatial transformation robustness across modern recognition architectures remain insufficiently understood. We investigate these costs directly, hypothesizing that learning robustness from transformed appearances can require substantially more data and model capacity than explicitly representing the transformations.

Madan et al.~\citep{madan2020category_pose} investigate generalization to unseen category--viewpoint combinations, showing that increasing the diversity of observed combinations improves generalization even when training-set size is held constant. Our compositional-generalization experiments instead examine whether explicitly fitting a known affine transformation family improves recognition of familiar classes under transformations observed only with other classes during training.

\paragraph{Fitting neural fields for image registration.} Neural fields have also been optimized directly for geometric alignment. In deformable image registration, methods such as IDIR~\citep{inr_deformable_registration} and NIR~\citep{nir} represent transformations as coordinate-based neural fields and optimize them to align two observed images. TP-INR also uses a neural field, but addresses a fundamentally different problem: rather than aligning two observations, it fits an observed image to a learned appearance representation. A shared neural field initialization is learned across training images, providing a starting point from which appearance and affine transformation parameters are jointly fitted to reconstruct each observation.

\paragraph{Implicit neural representations and meta-learned fitting.} Implicit neural representations (INRs) are neural fields that parameterize signals as continuous coordinate-based neural functions~\citep{siren,nerf}. SIREN~\citep{siren}, in particular, uses periodic activations to represent images and other continuous signals with high spatial fidelity. Gradient-based meta-learning provides a way to learn initial network parameters from which a model can be fitted rapidly to new observations: MAML~\citep{maml} introduced optimization of an initialization for fast adaptation, while Reptile~\citep{reptile} provides a computationally simpler alternative that avoids second-order derivatives. This idea has been applied directly to coordinate-based representations. MetaSDF~\citep{metasdf} learns an initialization of an implicit representation that can adapt to new shapes in a small number of gradient steps, while Learned Initializations~\citep{learned_inits} extends this approach across images, shapes, and scenes. More recently, \citet{mwt} optimize SIREN initialization and adaptation for downstream classification. TP-INR builds on this optimization-based view of INRs, but introduces an explicit separation between appearance and spatial transformations during adaptation. Rather than fitting an INR to reproduce both appearance and geometry through its network parameters, TP-INR jointly fits an appearance INR and six affine transformation parameters, with the transformation family defined independently of the learned representation.

\paragraph{Canonicalization and test-time transformation search.} Canonicalization addresses spatial variation by mapping different transformed versions of the same input to a common representative. Kaba et al.~\citep{learned_canonicalization} develop learned canonicalization functions and additionally consider an optimization-based formulation in which a learned energy function determines which transformed version of an input should be preferred. More recently, FoCal~\citep{focal} searches over transformations at test time and selects the view that is most likely under a pretrained foundation-model prior. These approaches demonstrate that transformations can be determined through explicit search, but use learned functions to evaluate candidate transformations. TP-INR instead fits affine transformation parameters by minimizing a predefined reconstruction objective against an appearance INR adapted to the observation. While the appearance initialization is learned from data, the transformation family and reconstruction objective are explicitly specified, rather than learning a separate function to predict or score transformations.

\section{Method}
\label{sec:method}

We introduce Transform-Parameterized Implicit Neural Representations (TP-INR), which jointly fit an appearance model and an explicit affine transformation to each observed image. Appearance is described by an implicit neural representation (INR), while spatial variation is parameterized by six affine parameters that act on the INR's input coordinates. During fitting, both are optimized to reconstruct the observation. We use meta-learning to learn an appearance initialization shared across training images, providing a common starting point for fitting new observations. For each image, an inner fitting loop adapts the appearance INR and affine transformation parameters jointly to reconstruct that image.

\subsection{Transform-Parameterized INR}
\label{sec:tp_inr}

Let $\Omega\subset[-1,1]^2$ denote the finite grid of image pixel coordinates, and let $I:\Omega\rightarrow\mathbb{R}$ denote an image. We represent appearance using a SIREN~\citep{siren}, $f_{\boldsymbol{\theta}}:[-1,1]^2\rightarrow\mathbb{R}$, with parameters $\boldsymbol{\theta}$, which can be evaluated at continuous coordinates $\mathbf{x}=(x,y)^\top$. We represent an affine transformation by six parameters
\begin{equation}
    \mathbf{A}_{\boldsymbol{\phi}}
    =
    \begin{bmatrix}
        a_{00} & a_{01} & t_x\\
        a_{10} & a_{11} & t_y
    \end{bmatrix},
    \qquad
    \boldsymbol{\phi}
    =
    (a_{00},a_{01},t_x,a_{10},a_{11},t_y),
\end{equation}
initialized to the identity transformation.

Because an INR operates directly on coordinates, the affine transformation can act on the INR's input coordinates rather than on a rasterized image. Writing $\mathcal{T}_{\boldsymbol{\phi}}(\mathbf{x})$ for the affine-transformed coordinate, TP-INR reconstructs an observation as
\begin{equation}
    \widehat{I}_{\boldsymbol{\theta},\boldsymbol{\phi}}(\mathbf{x})
    =
    f_{\boldsymbol{\theta}}
    \left(
        \mathcal{T}_{\boldsymbol{\phi}}(\mathbf{x})
    \right).
    \label{eq:tp_inr}
\end{equation}

To fit the appearance INR and affine transformation to an observed image, we jointly optimize $\theta$ and $\phi$ to minimize reconstruction error. At each fitting step, $T_\phi$ maps each observed-image pixel coordinate to a coordinate used to query the INR. The resulting INR output is compared with the observed pixel value.

\subsection{Anchored Coarse-to-Fine Fitting}
\label{sec:tp_inr_fit}

Simply fitting both $\theta$ and $\phi$ by minimizing pixel reconstruction error is insufficient: the INR can reconstruct a translated or rotated object by changing its own weights, without adjusting the affine parameters. Consequently, a low reconstruction error does not guarantee that spatial variation is captured by the affine transformation. To give different images a common appearance reference, we learn a single initialization $\theta_0$ across the training images.

During fitting, each image-specific INR is encouraged to remain close to this shared initialization, so spatial differences are preferentially explained by the affine transformation rather than by independent changes to the appearance model. For image $I_i$, let $k$ index the steps of its fitting loop, and let $\sigma_k$ denote the Gaussian blur scale (see below) of the reconstruction target at step $k$. We denote the fitting loss for image $i$ at step $k$ by $\mathcal{L}_i^{(k)}$:

\begin{equation}
\begin{aligned}
    \mathcal{L}^{(k)}_i
    &=
    \frac{1}{|\Omega|}
    \sum_{\mathbf{x}\in\Omega}
    \left[
        \widehat{I}_{\boldsymbol{\theta}_i^{(k)},\boldsymbol{\phi}_i^{(k)}}(\mathbf{x})
        -
        I_{i,\sigma_k}(\mathbf{x})
    \right]^2 \\
    &\quad +
    \lambda
    \left\|
        \boldsymbol{\theta}_i^{(k)}
        -
        \operatorname{sg}(\boldsymbol{\theta}_0)
    \right\|_2^2 ,
\end{aligned}
\label{eq:anchored_loss}
\end{equation}
where $\operatorname{sg}(\cdot)$ denotes stop-gradient, which keeps the shared initialization $\boldsymbol{\theta}_0$ fixed during image-specific fitting; it is updated separately through meta-learning. The second term penalizes deviations from this initialization, with regularization weight $\lambda=1.0$. This encourages the affine parameters to explain spatial differences while allowing the appearance INR to adapt when necessary, without enforcing a unique appearance--geometry decomposition.

Direct pixel alignment provides highly local gradients: when the initial misalignment between the input image and the appearance initialization is large, the corresponding image content may have little pixelwise overlap, providing weak gradients for the affine parameters. We therefore use progressively less blurred versions of the observed image as reconstruction targets:
\begin{equation}
    I_{i,\sigma}
    =
    \mathcal{N}
    \left(
        G_{\sigma} * I_i
    \right),
    \label{eq:gaussian_target}
\end{equation}
where $G_{\sigma}$ is a Gaussian kernel with standard deviation $\sigma$, and $\mathcal{N}$ rescales the blurred image to restore its intensity range, preventing smoothing from making the target too faint. This normalization is applied only when $\sigma>0$; for $\sigma=0$, the reconstruction target is the original image $I_i$. Over the $K=40$ fitting steps, we decrease the blur according to
\begin{equation}
    \sigma_k:
    \qquad
    \underbrace{8,\ldots,8}_{10}
    \rightarrow
    \underbrace{4,\ldots,4}_{10}
    \rightarrow
    \underbrace{2,\ldots,2}_{10}
    \rightarrow
    \underbrace{0,\ldots,0}_{10},
    \label{eq:blur_schedule}
\end{equation}
so the first 30 steps use progressively sharper targets, while the final 10 steps fit the original, unblurred image. The initial blur provides a broader alignment signal, after which finer image details progressively refine the fit.

We further bias the inner optimization toward explaining geometric variation before adapting appearance. The affine learning rate starts high and gradually decays over the inner loop, while the SIREN learning rate follows the complementary schedule, starting near zero and gradually increasing. We use smooth tanh schedules for both. This lets the affine parameters make large alignment updates early, while allowing progressively more appearance adaptation once the image and the appearance template are better aligned.

At each fitting step $k$, the image-specific appearance parameters $\boldsymbol{\theta}_i^{(k)}$ and affine parameters $\boldsymbol{\phi}_i^{(k)}$ are updated as follows:

\begin{align}
    \boldsymbol{\theta}_i^{(k+1)}
    &=
    \boldsymbol{\theta}_i^{(k)}
    -
    \eta_{\theta}^{(k)}
    \nabla_{\boldsymbol{\theta}}
    \mathcal{L}^{(k)}_i,
    \label{eq:theta_update}
    \\
    \boldsymbol{\phi}_i^{(k+1)}
    &=
    \boldsymbol{\phi}_i^{(k)}
    -
    \eta_{\phi}^{(k)}
    \nabla_{\boldsymbol{\phi}}
    \mathcal{L}^{(k)}_i .
    \label{eq:phi_update}
\end{align}

Together, the proximal anchor, blurred-target curriculum, and complementary learning rates bias the optimization toward explaining spatial discrepancies through $\boldsymbol{\phi}$ before modifying the appearance model.

\subsection{Meta-Learning the Appearance Initialization}
\label{sec:reptile}

The affine parameterization, proximal regularization, and coarse-to-fine fitting encourage spatial variation to be explained by the affine parameters. However, the appearance INR must still reconstruct different objects despite being constrained to remain close to a shared initialization. We therefore seek an initialization $\boldsymbol{\theta}_0$ from Eq.~\eqref{eq:anchored_loss} that allows accurate appearance reconstruction within a limited number of fitting steps. We learn this initialization using Reptile~\citep{reptile}, which repeatedly adapts copies of $\boldsymbol{\theta}_0$ to individual images and updates it toward the adapted weights.

Each training image is treated as a separate adaptation task. For image $I_i$, we initialize

\begin{equation}
    \boldsymbol{\theta}_i^{(0)}
    =
    \boldsymbol{\theta}_0,
    \qquad
    \boldsymbol{\phi}_i^{(0)}
    =
    \boldsymbol{\phi}_{\mathrm{id}},
\end{equation}

and perform $K$ fitting steps using the parameter updates in Eqs.~\eqref{eq:theta_update}--\eqref{eq:phi_update} and the coarse-to-fine blur schedule in Eq.~\eqref{eq:blur_schedule}.

After adapting a meta-batch $\mathcal{B}$, the shared initialization is updated using the Reptile pseudo-gradient
\begin{equation}
    \mathbf{g}_{\mathrm{Rep}}
    =
    \boldsymbol{\theta}_0
    -
    \frac{1}{|\mathcal{B}|}
    \sum_{i\in\mathcal{B}}
    \boldsymbol{\theta}_i^{(K)}.
    \label{eq:reptile}
\end{equation}

We apply this pseudo-gradient using Adam with learning rate $10^{-4}$. Only $\boldsymbol{\theta}_0$ is meta-learned; the fitted affine parameters are discarded after each task because they describe image-specific spatial configurations.

\subsection{Inference and TP-INR Representation}
\label{sec:tp_inr_inference}

For a new observation $I^\star$, we initialize the appearance parameters at the learned initialization $\boldsymbol{\theta}_0^\star$ and the affine parameters at identity, $\boldsymbol{\phi}_{\mathrm{id}}$. We then perform the $K$ fitting steps defined by Eqs.~\eqref{eq:theta_update}--\eqref{eq:phi_update}, using the anchored reconstruction loss in Eq.~\eqref{eq:anchored_loss} and the blur schedule in Eq.~\eqref{eq:blur_schedule}. This produces image-specific fitted parameters $(\boldsymbol{\theta}_I^\star,\boldsymbol{\phi}_I^\star)$ without updating the shared initialization or requiring class labels or transformation annotations. Rather than learning a network to predict transformations, TP-INR infers the affine parameters directly through fitting the reconstruction objective, allowing the same predefined transformation model to be applied to new appearances.

After fitting, we use the fitted affine to map the \emph{original observation} into the inferred appearance reference frame:
\begin{equation}
    I_{\mathrm{TP}}(\mathbf{x})
    =
    I^\star
    \left(
        \mathcal{T}^{-1}_{\boldsymbol{\phi}_{I}^{\star}}
        (\mathbf{x})
    \right).
    \label{eq:tp_output}
\end{equation}
This final conversion uses bilinear sampling. Importantly, resampling occurs only after the affine has been inferred; during optimization, the affine acts directly on the continuous INR coordinates as in Eq.~\ref{eq:tp_inr}.

\begin{figure}[t]
    \centering
    \includegraphics[width=\linewidth]{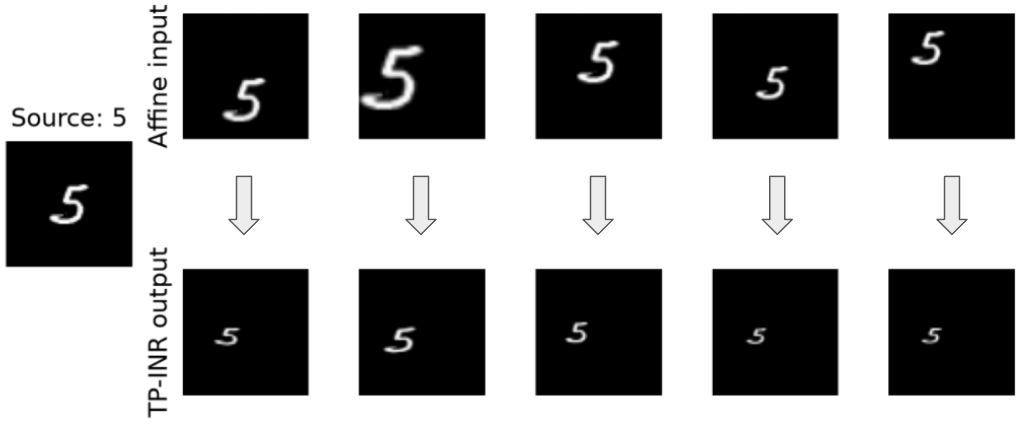}
    \caption{\textbf{Consistent preprocessing across spatial transformations.} Five randomly sampled translations and scales of the same MNIST digit (top) are independently processed by TP-INR (bottom). We use the TP-INR model trained on the full affine-transformed MNIST training set. Despite differences in input position and scale, the outputs exhibit similar spatial configurations. This illustrates how TP-INR reduces spatial variation without requiring a predefined canonical orientation.}
    \label{fig:tp_inr_examples}
\end{figure}

\begin{figure*}[t]
    \centering
    \begin{minipage}[t]{0.32\linewidth}
        \centering
        \includegraphics[width=\linewidth]{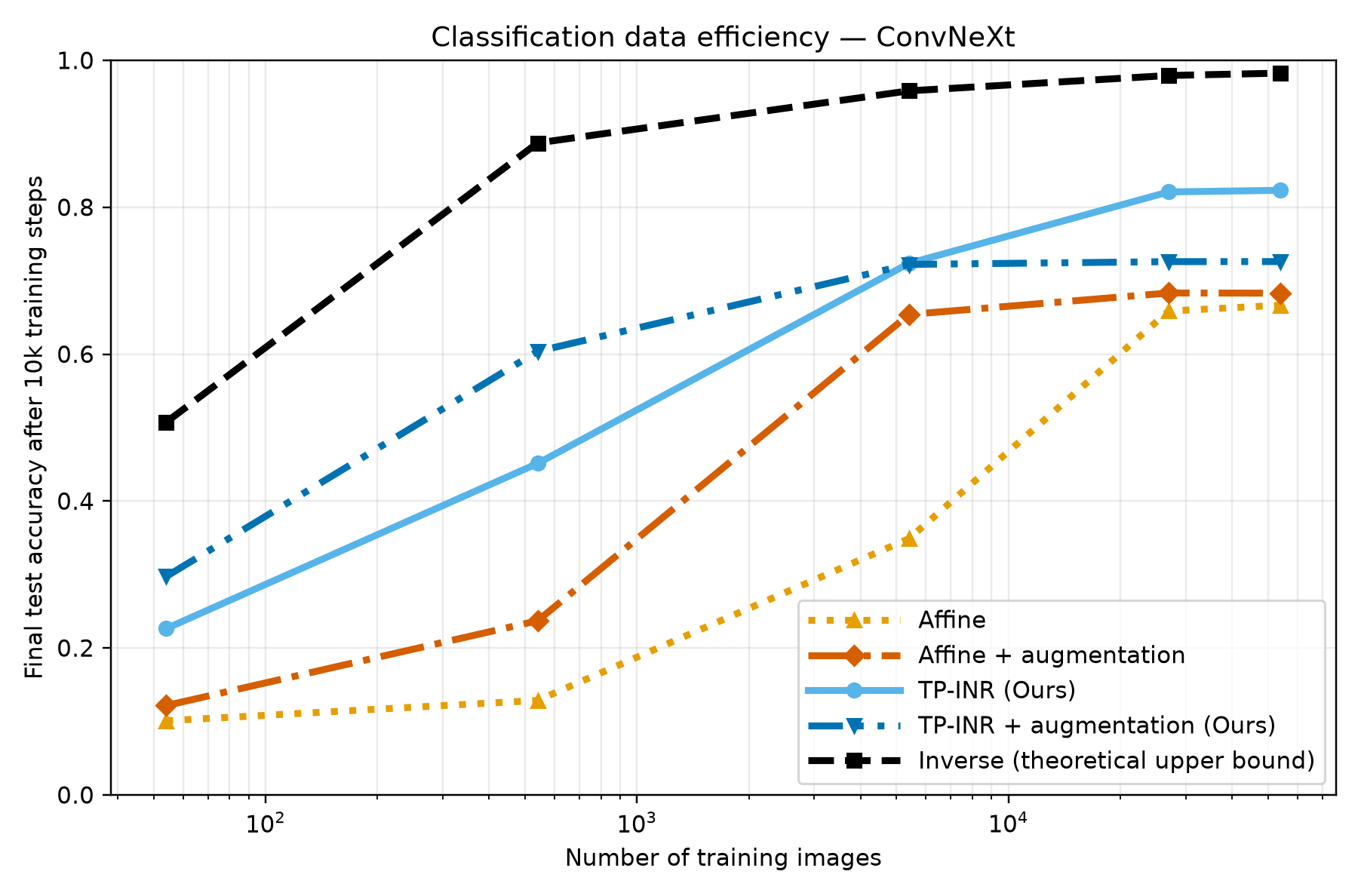}
        \par\smallskip
        {\small (a) ConvNeXt}
    \end{minipage}\hfill
    \begin{minipage}[t]{0.32\linewidth}
        \centering
        \includegraphics[width=\linewidth]{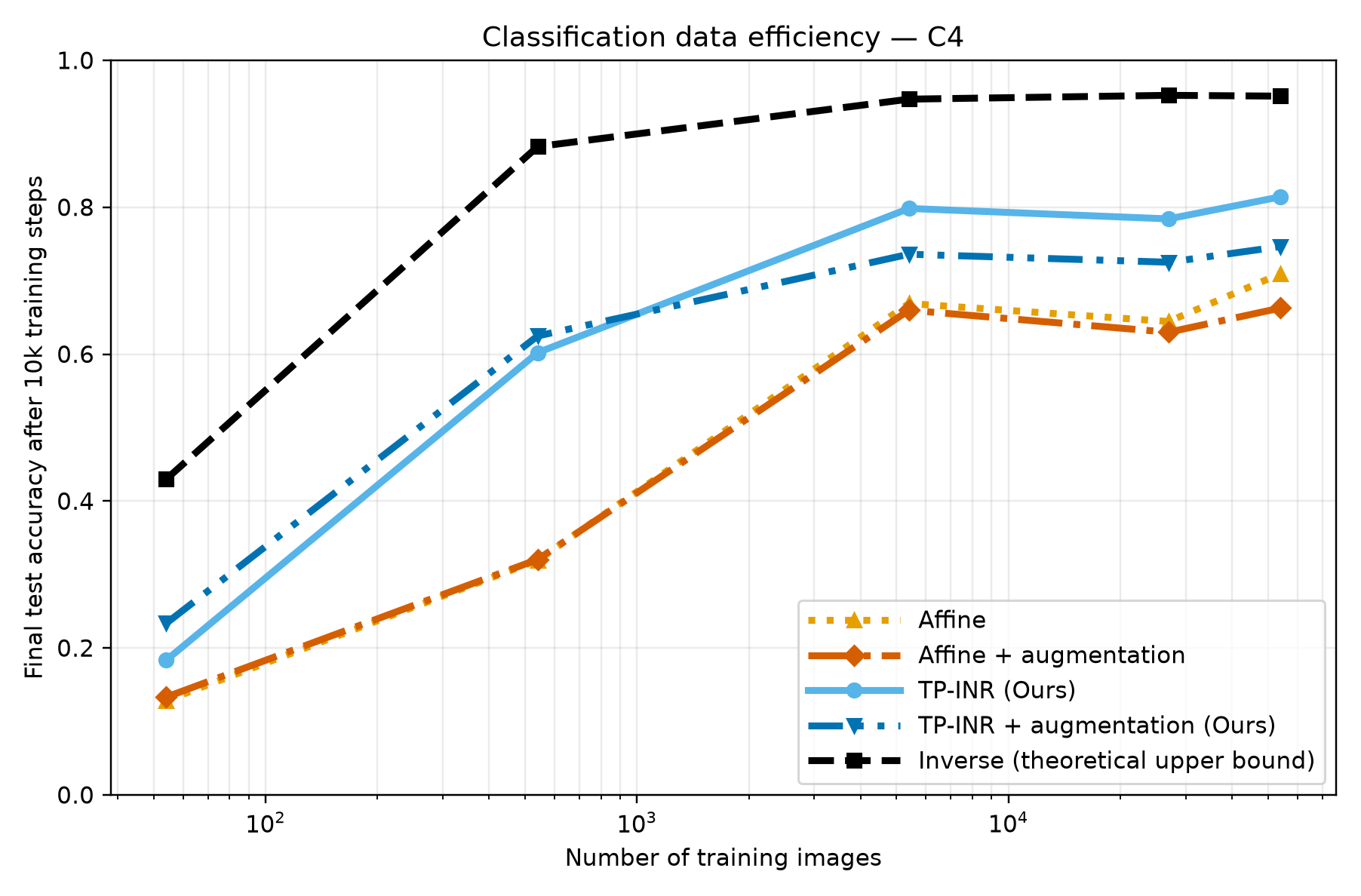}
        \par\smallskip
        {\small (b) $C_4$ invariant CNN}
    \end{minipage}\hfill
    \begin{minipage}[t]{0.32\linewidth}
        \centering
        \includegraphics[width=\linewidth]{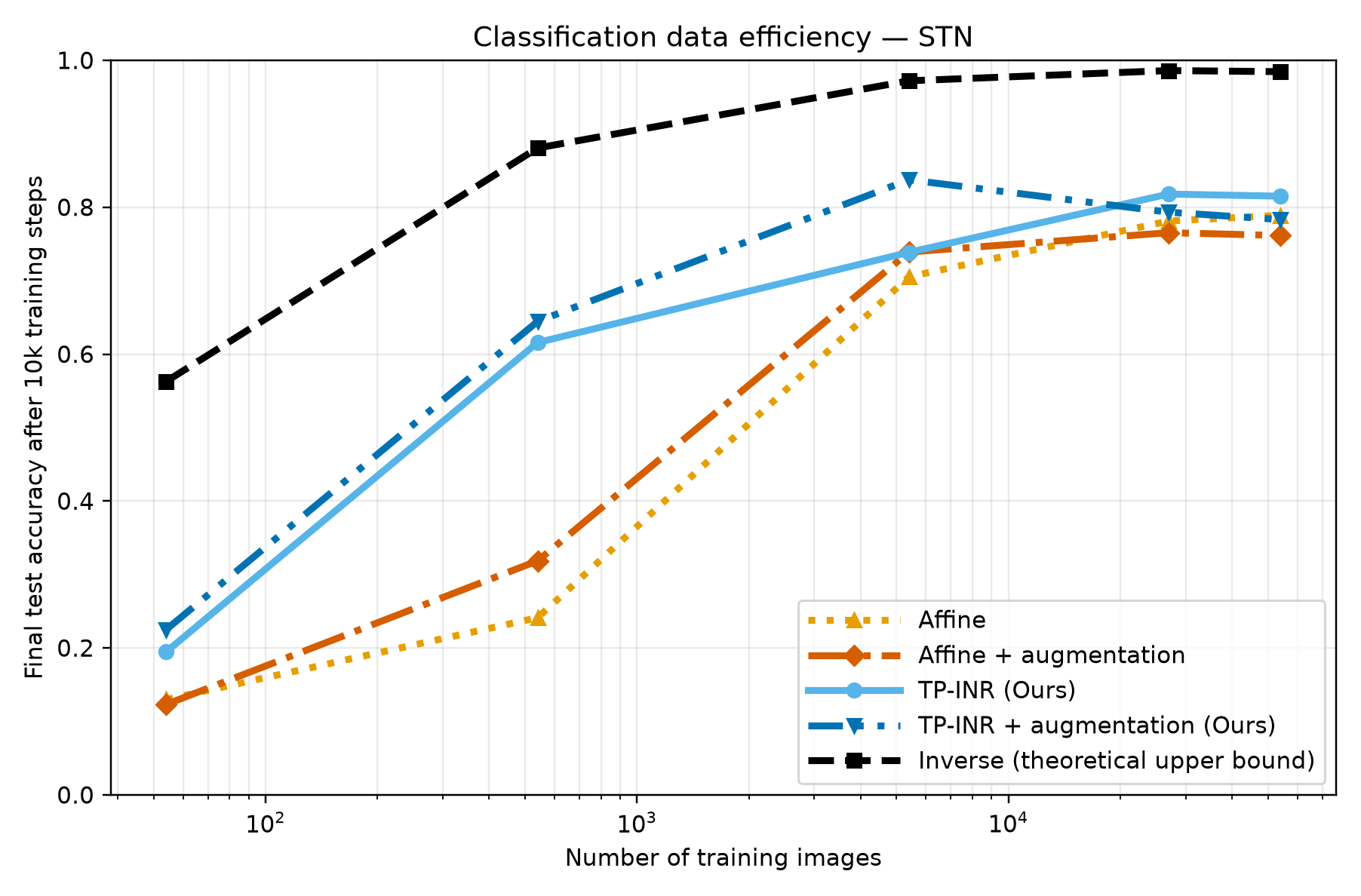}
        \par\smallskip
        {\small (c) Spatial Transformer Network}
    \end{minipage}

    \caption{
        \textbf{Data efficiency costs.}
        Extending the ViT results in Figure~\ref{fig:exp1_vit} with more architectures. The appearance-only upper bound reaches 90\% accuracy after $1k$ samples, showing that appearance-only can be learned relatively easily. When adding spatial transformations there is a huge drop in accuracy, requiring $100$x-$1,000$x more training data to achieve similar accuracy. We conclude that existing models memorize transformations at large data cost. Fitting by TP-INR preprocessing improves data efficiency across
        all three architectures, particularly in the low-data regime.
    }
    \label{fig:exp1_backends}
\end{figure*}

\section{Experiments}
\label{sec:experiments}

Our experiments investigate the cost of spatial transformations memorization in existing models, measured in the amount of training data, model capacity and the generalization capacity of transformations between object classes. We evaluate if our TP-INR approach of explicitly fitting transformations reduces this cost.

\subsection{Implementation Details}
\label{sec:implementation}

We center $28\times28$ MNIST digits on a $64\times64$ canvas and apply a randomly sampled affine transformation consisting of translation, rotation, isotropic scaling, and shear. We sample rotations up to $\pm45^\circ$, scales in $[0.5,2.0]$, shear up to $\pm15^\circ$, and translations up to $\pm16$ pixels. Scale is sampled log-uniformly, while the other parameters are sampled uniformly. In addition to the transformed \textit{affine} images, we construct a ground truth \textit{inverse} condition by applying the exact inverse of the sampled transformation to the transformed image. This provides an upper bound reference for recognition, modeling that a good spatial transformation is found. Inverse warping cannot necessarily recover information lost through cropping or interpolation, and thus is a realistic upper bound.

We use $54k$ images from the MNIST training set and construct nested training subsets containing $54$, $540$, $5.4k$, $27k$, and $54k$ examples. All models are evaluated on the full $10k$-image MNIST test set and trained for a fixed number of steps. For TP-INR, a separate Reptile initialization is trained for each training-set size using only the corresponding affine training subset. The same subset-specific initialization is then used to fit the matching training and test images independently. Test-time fitting does not update the globally shared initialization and uses no class labels. For recognition, we use AdamW with learning rate $3\times10^{-4}$, weight decay $0.05$, a $250$-step warmup followed by cosine decay, and batch size $50$. Experiments~1 and~2 train for $10k$ optimization steps.

To evaluate data-augmentation, we add affine transformations during classifier training: rotations from $[-5^\circ,5^\circ]$, translations from $[-2,2]$ pixels per axis, shear angles from $[-3^\circ,3^\circ]$ per axis, and isotropic scales sampled log-uniformly from $[0.95,1.05]$. Augmentation is applied only during training, and after TP-INR fitting when applicable.

\subsection{Experiment 1: Data Efficiency Costs}
\label{sec:exp1}

We compare data efficiency costs of spatial-transformations  to the costs of using the appearance-only upper bound, using the ground-truth inverse spatial transformation. We compare five conditions across the nested training subsets: \textit{Affine}, \textit{Affine + Augmentation}, \textit{TP-INR}, \textit{TP-INR + Augmentation}, and \textit{Inverse}. We evaluate four architectures: a Vision Transformer (ViT) \citep{vit}, a ConvNeXt \citep{convnext}, a Spatial Transformer Network (STN) \citep{spatial_transformer}, and a $C_4$ rotation-invariant convolutional network \citep{chen2020group, group_equivariant_cnns}. We use compact models with approximately $100k$ trainable parameters each: $109{,}578$ for the ViT, $97{,}322$ for ConvNeXt, $101{,}840$ for the STN, and $89{,}802$ for the $C_4$ model.

The ViT comparison is shown in Figure~\ref{fig:exp1_vit}, the others in Figure~\ref{fig:exp1_backends}. Across all four backends, the existing models require $100$x-$1,000$x more training data to get similar accuracy as the appearance-only upper bound. Data-augmentation helps most in the low-data regime, but cannot close the gap. The upper bound shows that appearance-only can be learned relatively easy, and reaches good accuracy after around $1k$ samples, but that adding spatial transformations cannot even close this gap with 50x more data. When using fitting instead of memorization, TP-INR improves data efficiency.

These benefits remains even for architectures that already contain explicit spatial inductive biases. In particular, both the STN and $C_4$ model benefit substantially from TP-INR at small dataset sizes, suggesting that explicitly resolving affine variation before recognition reduces the learning burden beyond the spatial structure supplied by these architectures.

We conclude that existing architectures learn appearance efficiently, but that spatial transformations incurs a large cost on the number of training data. Fitting transformations, instead of memorizing them, helps alleviate data costs.

\subsection{Experiment 2: Model Capacity Costs}
\label{sec:exp2}

We evaluate model capacity as the number of trainable parameters, and compare accuracy to the appearance-only upper bound. We vary model capacity through ViT embedding width, depth, and number of attention heads jointly. TP-INR uses a small shared preprocessing model with $50{,}049$ parameters. We use $54k$ training images and all classifiers are trained for $10k$ optimization steps. We investigate the same five input conditions as in Experiment~1.

\begin{figure}[t]
    \centering
    \includegraphics[width=1.0\linewidth]{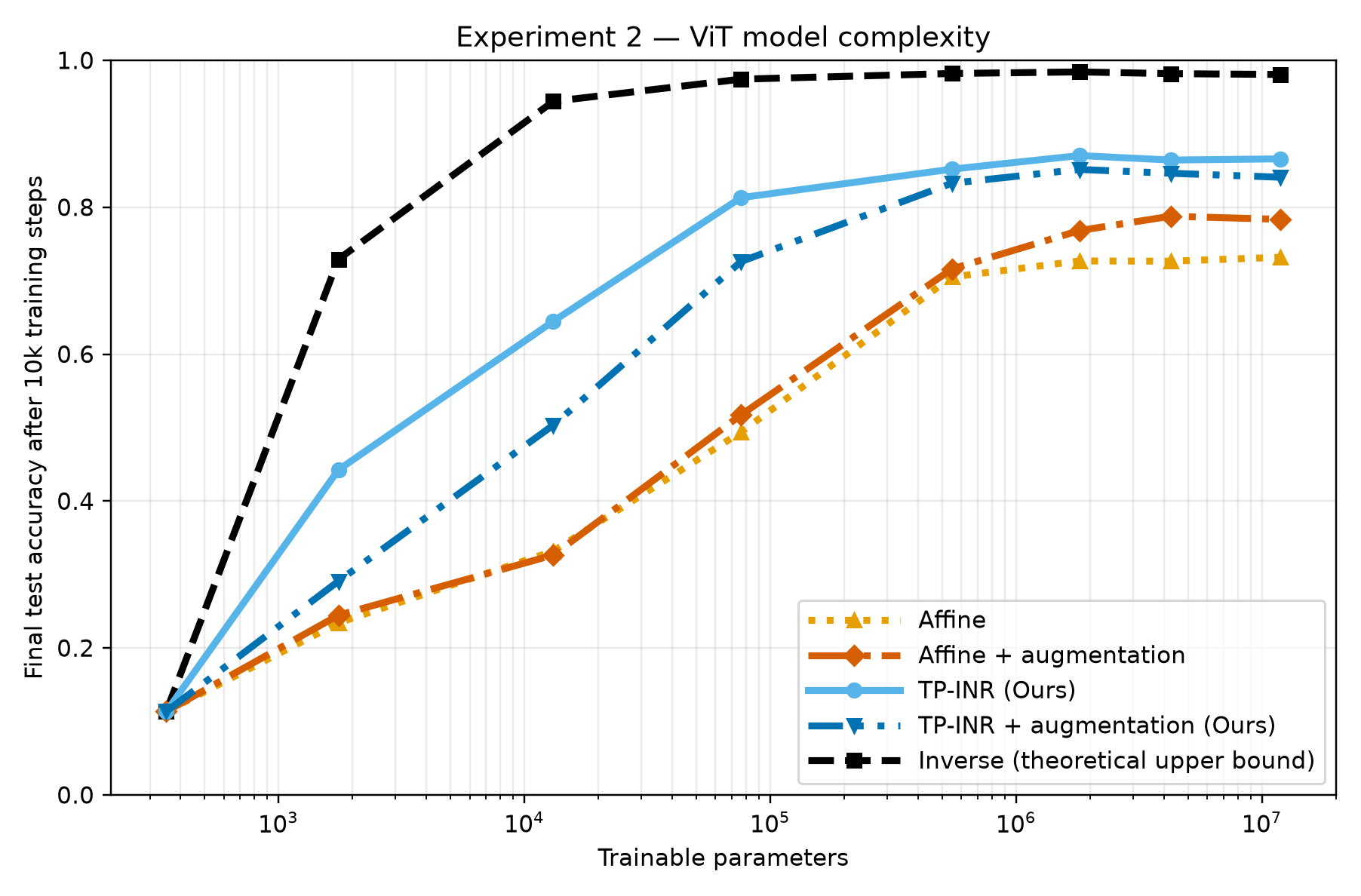}
    \caption{
        \textbf{Model capacity costs.} Accuracy for ViTs for increasing number of learnable parameters. The apperance-only upper bound requires only $10k$ parameters to get good accuracy. Adding spatial transformations requires $100$x-$1,000$x more parameters to get similar accuracy. Fitting transformations through TP-INR  improves model capacity.       
    }
    \label{fig:exp2}
\end{figure}

Figure~\ref{fig:exp2} shows that appearance-only can be learned well with a model capacity of only $10k$ parameters. To get similar accuracy when adding spatial transformations, the model requires $100$x-$1,000$x more parameters. Dealing with spatial transformations demand a significant increase in model capacity. Fitting the transformations through TP-INR provides substantial gains. For example, at roughly $10^4$ parameters, TP-INR reaches about $62\%$ accuracy compared with approximately $32\%$ for the affine condition. Increasing model capacity improves recognition of affine-transformed inputs. TP-INR retains its advantage across almost the entire capacity range. 

We conclude that relatively few  learnable parameters in a ViT are needed for learning appearance variations, but that spatial variations incurs a large capacity cost. Fitting transformations, instead of memorizing them, helps alleviate model capacity.

\subsection{Experiment 3: Compositional Generalization}
\label{sec:exp3}

To evaluate if learned spatial transformations generalize across classes we create two groups, where we the \textit{even} digits of MNIST are affine-transformed, and the \textit{odd} digits of MNIST are inverse-aligned, and thus do not have spatial transformations. Thus, all 10 digit classes are represented, but the affine transformations are observed only on even digits. At test time, all digits are affine-transformed. Recognizing odd digits therefore requires learning that spatial transformations generalize across training classes.

We evaluate ViT, ConvNeXt, STN, and $C_4$ classifiers under four conditions: baseline, baseline with augmentation, TP-INR, and TP-INR with augmentation. TP-INR is trained only on the mixed training set; its shared initialization is then frozen, and each training and test image is fitted independently. Baseline classifiers receive the original images, while TP-INR classifiers receive their preprocessed counterparts. Augmented conditions use the same online affine augmentation as Experiments~1 and~2, applied during classifier training and, for TP-INR, after preprocessing. No augmentation is applied at evaluation. All classifiers train for $20k$ steps on $54k$ images and are evaluated on the same $10k$ test examples.

\begin{figure*}[t]
    \centering
    \includegraphics[width=\textwidth]{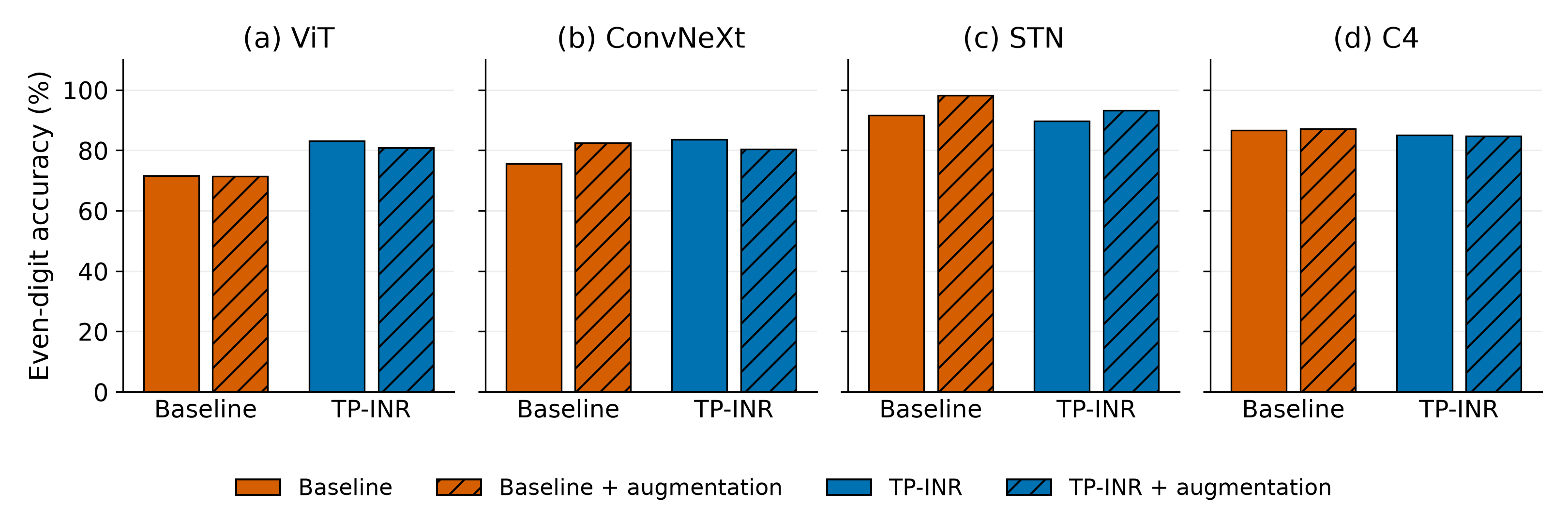}
    \caption{
        \textbf{Recognition of classes observed under affine variation during training.} Results for \textit{even} MNIST digits where models are trained on affine-transformed \textit{even} MNIST digits and inverse-transformed \textit{odd} MNIST digits and evaluated on an affine transformed test set for all digits. 
        \textit{Even}-digit accuracy is high across conditions, confirming results in Figure~\ref{fig:exp1_vit}. The \textit{even} classes generalize well. 
    }
    \label{fig:exp5-even}
\end{figure*}

\begin{figure*}[t]
    \centering
    \includegraphics[width=\textwidth]{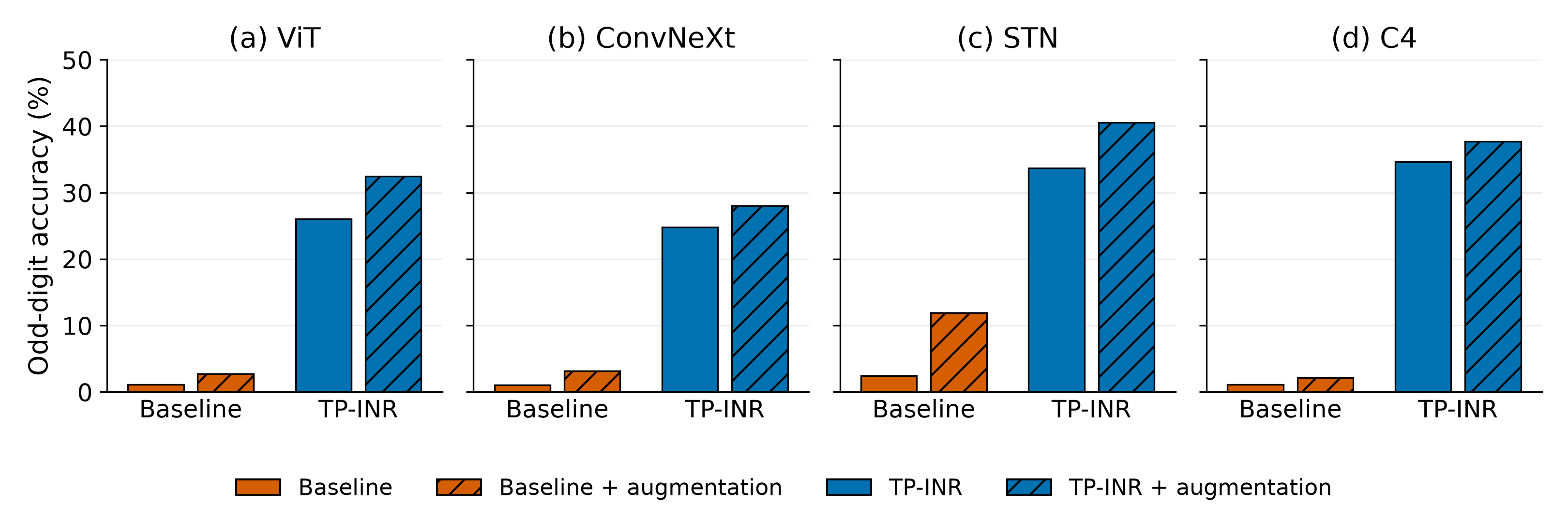}
    \caption{
        \textbf{Transfer to unseen class-transformation combinations.} Results for \textit{odd} MNIST digits where models are trained on affine-transformed \textit{even} MNIST digits and inverse-transformed \textit{odd} MNIST digits and evaluated on an affine transformed test set for all digits. There is a huge drop in accuracy for all models, compared to the \textit{even}-digit accuracy in Figure~\ref{fig:exp5-even}). Data-augmentation helps 5\%-10\%, and TP-INR helps 25\%-30\%. Learned spatial transformations do not generalize across classes.
    }
    \label{fig:exp5-transfer}
\end{figure*}

In Figure~\ref{fig:exp5-even}, we evaluate if the experimental setus reasonable. It shows that for the \textit{even} digits, \ie, when all images have spatial transformations, the accuracy of the baselines is reasonable, and that the accuracy of TP-INR is similar, confirming the results in Figure~\ref{fig:exp1_vit}, as expected. In Figure~\ref{fig:exp5-transfer} we evaluate if spatial transformations generalize to the  \textit{odd} digits. We observe a significant drop in accuracy for all models. The data-augmentation helps 5\%-10\%, and TP-INR helps 25\%-30\%. 

We conclude that a ViT memorizes spatial transformations per class, and learning spatial-transformations does not generalize to other classes. Fitting a TP-INR does not fully address this problem although helps significantly. 

\section{Discussion}
\label{sec:discussion}

We investigate the costs for learning appearance-only vs learning spatial transformations. Our results show that learning appearance-only requires modest data samples, small model capacity, and generalize well to unseen appearances. In contrast, learning spatial transformations take up the large majority of training samples, model parameters and the same spatial transformations do not generalize to different appearances. We introduce TP-INR, a method for fitting spatial transformations instead of memorizing them, and we show that this reduces the costs for data collection and model capacity, while retaining modest generalization of spatial transformations. 

There are several limitations. First, our experiments are restricted to MNIST and affine transformations. Images are simple and typically contain a single object. For more complex natural images, where multiple structures, backgrounds, or local deformations contribute to the reconstruction loss, a single global affine transformation may provide a much weaker optimization signal and may require a more structured or hierarchical fitting procedure. Extending TP-INR to richer or nonrigid transformation families would likewise require an appropriate parameterization. Second, inference requires iterative optimization for every image, possibly making TP-INR more computationally expensive at test time than some feed-forward recognition models. There are several interesting direction for follow-up research.

More broadly, our results suggest that spatial invariance should not be treated purely as something a high-dimensional neural network should memorize from transformed examples. When the relevant transformation structure is known, we believe it should be made explicit in the model rather than left to emerge implicitly in learned weights and activations. Per-image fitting offers one alternative to predicting transformation parameters with another network. TP-INR instead treats the transformation as an inference variable and determines it through optimization against the observation itself. We believe this separation is a promising direction: learn appearance from data, represent known transformations explicitly, and infer through test-time optimization how they combine for each observation. 

The current trend of scaling models to larger data and larger capacity comes at a substantial cost to the environment, the economy in a scarcity of memory capacity, and a dependency on large third-party commercial companies who are the only ones that can train such huge models. We believe that increasing data-efficiency, parameter-efficiency, and generalization capabilities will make AI training less resource dependent and more inclusive.

\newpage
{
    \small
    \bibliographystyle{ieeenat_fullname}
    \bibliography{references}
}

\end{document}